\documentclass[11pt,letterpaper]{article}

\usepackage[T1]{fontenc}
\usepackage[utf8]{inputenc}
\usepackage[margin=1in,headheight=15pt]{geometry}
\usepackage{mathpazo}
\usepackage[scaled=0.92]{helvet}
\usepackage{microtype}
\usepackage{amsmath,amssymb}
\usepackage{graphicx}
\usepackage{booktabs}
\usepackage{array}
\usepackage{tabularx}
\usepackage{multirow}
\usepackage{xcolor}
\usepackage{tikz}
\usetikzlibrary{arrows.meta,positioning,shapes.geometric,calc,fit}
\usepackage{caption}
\usepackage{enumitem}
\usepackage{cite}
\usepackage{titlesec}
\usepackage{fancyhdr}
\usepackage{hyperref}

\definecolor{siNavy}{HTML}{1B2A4A}
\definecolor{siSlate}{HTML}{64748B}
\definecolor{siRed}{HTML}{8B2626}
\definecolor{siGreen}{HTML}{2D6A3E}
\definecolor{siGold}{HTML}{B58B2E}
\definecolor{siCream}{HTML}{FAF8F3}
\definecolor{siRule}{HTML}{C5A869}
\definecolor{siLink}{HTML}{1E4E79}

\hypersetup{
  colorlinks=true,
  linkcolor=siLink,
  citecolor=siLink,
  urlcolor=siLink,
  pdftitle={From Artificial Intelligence to Synthesized Intelligence: Toward Honest, Capable, and Deterministic Cognition},
  pdfauthor={Kevin McNamara},
  pdfsubject={Artificial Intelligence (cs.AI)},
  pdfkeywords={Synthesized Intelligence, Vector Symbolic Architectures, Hyperdimensional Computing, Hallucination, Calibrated Abstention, Deterministic Cognition, Neuro-Symbolic Systems}
}

\titleformat{\section}{\large\bfseries\color{siNavy}}{\thesection.}{0.5em}{}[\vspace{2pt}{\color{siRule}\titlerule[0.6pt]}]
\titleformat{\subsection}{\normalsize\bfseries\color{siNavy}}{\thesubsection}{0.5em}{}
\titlespacing*{\section}{0pt}{14pt plus 3pt minus 2pt}{7pt plus 2pt}
\titlespacing*{\subsection}{0pt}{10pt plus 2pt minus 2pt}{4pt plus 1pt}

\renewcommand{\headrulewidth}{0.3pt}
\renewcommand{\headrule}{\hbox to\headwidth{\color{siRule!60}\leaders\hrule height \headrulewidth\hfill}}
\fancypagestyle{plain}{\fancyhf{}\fancyfoot[C]{\footnotesize\thepage}\renewcommand{\headrulewidth}{0pt}}

\newenvironment{grounding}[1]{%
  \par\medskip
  \noindent\begingroup
  \leftskip=0.8em\rightskip=0.4em
  \noindent{\bfseries\color{siNavy}Grounding example --- #1.}\enspace
}{%
  \par\endgroup\medskip
}

\begin{document}
\thispagestyle{plain}

\begin{center}
  {\LARGE\bfseries\color{siNavy} From Artificial Intelligence to Synthesized Intelligence:\\[4pt]
  \Large Toward Honest, Capable, and Deterministic Cognition\par}
  \vspace{12pt}
  {\large\bfseries Kevin McNamara\par}
  \vspace{3pt}
  {\normalsize McNamara Group Inc., New Jersey, USA\par}
  {\small\texttt{kevin@mcnamara-group.com}\par}
  \vspace{6pt}
  {\small\color{siSlate} December 2026\par}
\end{center}
\vspace{4pt}
{\color{siRule}\hrule height 0.8pt}
\vspace{10pt}

\begin{abstract}
\noindent
Contemporary artificial intelligence systems are extraordinary statistical engines: they compress the surface regularities of human-generated data and continue them with remarkable fluency. Yet they remain ``artificial'' in a sense sharper than their founders intended, because they routinely generate plausible but fabricated content. Recent theoretical work has hardened this observation into formal bounds. Calibrated language models must hallucinate at rates bounded below by the singleton statistics of their training data~\cite{kalai2024}; generative error is provably at least as hard as validity classification, and prevailing benchmarks actively reward confident guessing over calibrated abstention~\cite{kalai2025}; and under general computability-theoretic assumptions, hallucination in this paradigm is formally inevitable~\cite{xu2024}. Fabrication is therefore not an engineering defect awaiting a patch; it is a structural property of making probabilistic continuation the core cognitive operation.

This paper develops the architectural case and empirical validation for progressing from Artificial Intelligence (AI) toward \textit{Synthesized Intelligence (SI)}: intelligence constructed through compiled, auditable, and reversible algebraic operations over structured high-dimensional representations. SI systems are designed to be \textit{honest} (grounded assertion or explicit abstention, never invention), \textit{capable} (compositional binding, structured query, and analogy), and \textit{deterministic} (bit-exact repeatability under identical structured inputs). Drawing on the reconstructive nature of human memory, the historical origins of neural computation, formal limits on generative modeling, and two decades of progress in Vector Symbolic Architectures (VSA) and neuro-vector-symbolic methods---including IBM Research's NVSA program---I argue that deterministic, editable, high-dimensional representations provide a concrete technical foundation for trustworthy cognition. To ground these architectural claims directly, Section~\ref{sec:empirical} presents a reproducible four-experiment empirical evaluation on a textbook bipolar Multiply--Add--Permute (MAP) substrate at $D \in \{1{,}000, 4{,}000, 10{,}000\}$: calibrated abstention achieves $0/2{,}000$ fabrications ($F_1 = 1.000$) across a $23.6\sigma$ empty separation margin; measured signal-to-noise ratio tracks the theoretical $\sqrt{D/N}$ law across thirteen superposition loads while intermediate role cleanup preserves $93.5\%$ two-hop analogy accuracy at $N = 200$; 100 repeated passes over $2{,}000$ facts are bit-exact with $100\%$ surgical insertion, update, and deletion accuracy and zero collateral answer drift; and core algebraic operations run in microseconds on a commodity CPU. The paper concludes with a comparative synthesis and the bounded engineering problems that remain between substrate and deployed system.
\end{abstract}

\section{Why ``Artificial''? The Naming and the Core Defect}
\label{sec:why-artificial}

The term ``artificial intelligence'' was chosen deliberately. In their 1955 proposal for the Dartmouth Summer Research Project, John McCarthy, Marvin Minsky, Nathaniel Rochester, and Claude Shannon framed the founding conjecture of the field: that every feature of learning and intelligence could in principle be described precisely enough for a machine to simulate it~\cite{mccarthy1955}. The operative word was \textit{simulate}. The ambition was imitation of intelligent behavior, not synthesis of a trustworthy cognitive substrate, and the adjective ``artificial'' quietly encoded that distinction.

Seventy years later the label has acquired a sharper and less flattering meaning. Modern large language models are trained, at bottom, to assign probability to continuations: given a context, produce the most plausible next token. When the statistical machinery encounters gaps, ambiguity, or distributional novelty, it does exactly what it was optimized to do---it continues plausibly. The result is hallucination: the confident invention of facts, citations, events, quantities, and biographical details that do not exist. Surveys of the phenomenon document its pervasiveness across tasks, modalities, and model families~\cite{ji2023,huang2025}.

What has changed in the last two years is that hallucination has moved from anecdote to theory, and the theory is unforgiving to the paradigm. Four independent lines of formal work converge on the same conclusion:
\begin{itemize}[leftmargin=1.4em,itemsep=3pt]
  \item \textbf{Calibration implies fabrication.} Any language model well calibrated to its training distribution must hallucinate on the long tail of facts that appear rarely or once, at a rate tied to the singleton statistics of the corpus~\cite{kalai2024}. Perfect training data does not rescue the model; the bound is intrinsic.
  \item \textbf{Generation is harder than verification.} Hallucination reduces to binary classification: if a system cannot reliably distinguish valid statements from invalid ones---the ``Is-It-Valid'' problem---its generative error rate is bounded below by a multiple of its classification error~\cite{kalai2025}. Errors in the easy problem guarantee errors in the hard one.
  \item \textbf{The incentives entrench the defect.} Prevailing benchmarks grade accuracy without rewarding abstention, so a model that guesses when uncertain outscores one that honestly declines. Post-training thus optimizes models to be confident test-takers, preserving hallucination through the very pipeline meant to remove it~\cite{kalai2025}.
  \item \textbf{Breadth trades against consistency.} Formal analyses of language generation show that models generalizing beyond their training data face an inherent trade-off between avoiding invalid outputs and generating the full diversity of valid ones; pressing on one failure inflates the other~\cite{kleinberg2024,kalavasis2025}. A parallel computability-theoretic argument reaches the same destination: for the general class of computable targets, hallucination by an LLM-style learner is unavoidable~\cite{xu2024}.
\end{itemize}

\begin{grounding}{the birthday test}
Ask a state-of-the-art model for an obscure researcher's date of birth, with explicit instructions to answer only if it knows. Across repeated attempts, models return multiple different concrete dates---all confident, all wrong~\cite{kalai2025}. The theory says this is not a lapse but the expected behavior: a birthday that appears once (or never) in the corpus is a statistical singleton, and a calibrated generator facing a singleton must guess. The bound is quantitative: if roughly $20\%$ of such facts occur exactly once in training, the model's hallucination floor on that class of questions is comparable~\cite{kalai2024,kalai2025}. No amount of scale changes the arithmetic---scale changes which facts are singletons, not the fate of the singletons.
\end{grounding}

The implication deserves to be stated plainly. Hallucination is not a peripheral bug to be aligned away; it is a direct consequence of making probabilistic continuation the core cognitive operation. An intelligence whose primary act is plausible completion will, by construction, fill voids with plausible fabrications. Calling such systems ``artificial'' is therefore accurate in a deeper sense than the 1956 organizers intended: the intelligence is laced with made-up content, and the theory now establishes that it must be.

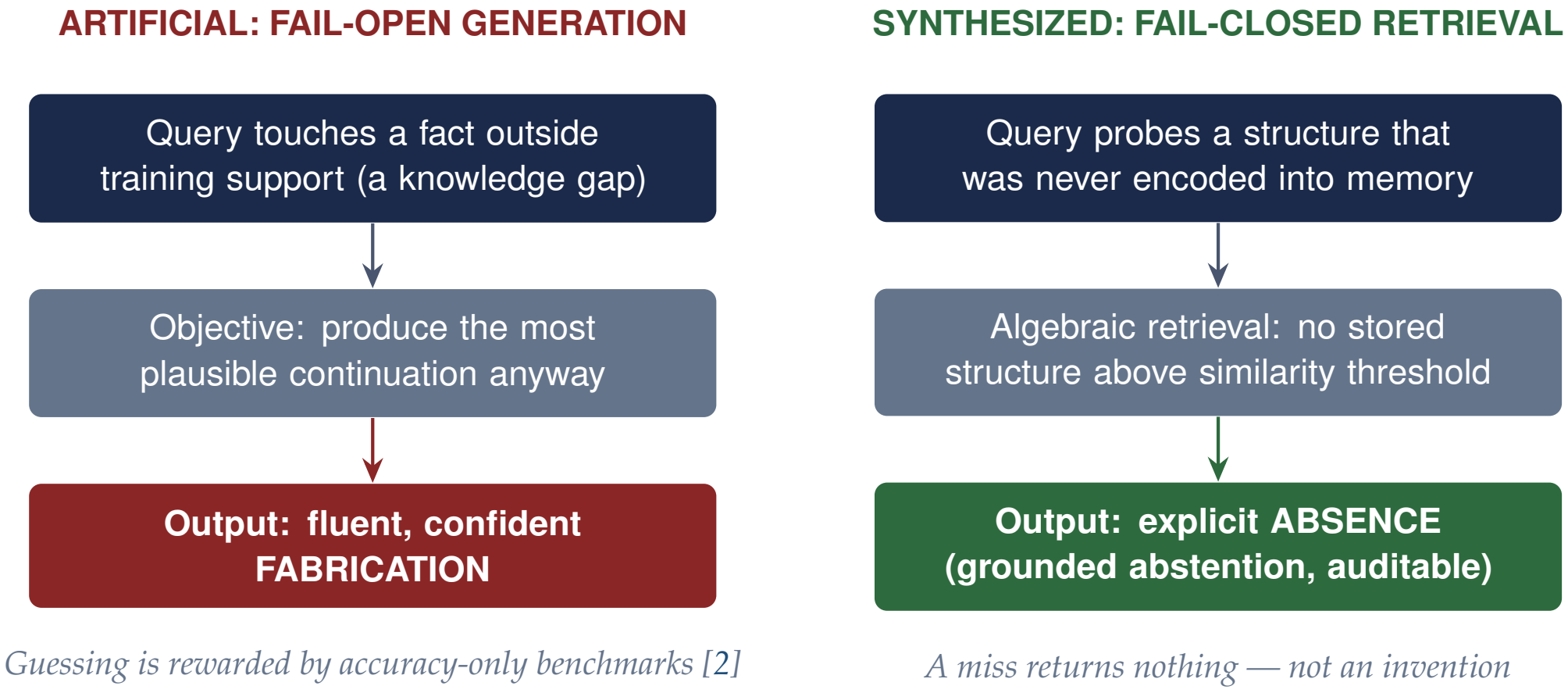
\begin{figure}[t]
\centering
\begin{tikzpicture}[
  node distance=0.55cm and 1.2cm,
  box/.style={rectangle, rounded corners=3pt, text width=5.4cm, minimum height=1.05cm, align=center, font=\footnotesize\sffamily, text=white, inner sep=6pt},
  arr/.style={-{Stealth[length=6pt,width=5pt]}, thick},
  hdr/.style={font=\footnotesize\bfseries\sffamily, align=center},
  note/.style={font=\scriptsize\itshape\color{siSlate}, align=center}
]
  \node[hdr, text=siRed] (lh) {ARTIFICIAL: FAIL-OPEN GENERATION};
  \node[box, fill=siNavy, below=0.35cm of lh] (l1) {Query touches a fact outside\\training support (a knowledge gap)};
  \node[box, fill=siSlate, below=0.55cm of l1] (l2) {Objective: produce the most\\plausible continuation anyway};
  \node[box, fill=siRed, below=0.55cm of l2] (l3) {\textbf{Output: fluent, confident}\\\textbf{FABRICATION}};
  \node[note, below=0.22cm of l3] {Guessing is rewarded by accuracy-only benchmarks~\cite{kalai2025}};

  \draw[arr, color=siNavy!80] (l1) -- (l2);
  \draw[arr, color=siRed] (l2) -- (l3);

  \node[hdr, text=siGreen, right=1.3cm of lh] (rh) {SYNTHESIZED: FAIL-CLOSED RETRIEVAL};
  \node[box, fill=siNavy, below=0.35cm of rh] (r1) {Query probes a structure that\\was never encoded into memory};
  \node[box, fill=siSlate, below=0.55cm of r1] (r2) {Algebraic retrieval: no stored\\structure above similarity threshold};
  \node[box, fill=siGreen, below=0.55cm of r2] (r3) {\textbf{Output: explicit ABSENCE}\\\textbf{(grounded abstention, auditable)}};
  \node[note, below=0.22cm of r3] {A miss returns nothing --- not an invention};

  \draw[arr, color=siNavy!80] (r1) -- (r2);
  \draw[arr, color=siGreen] (r2) -- (r3);
\end{tikzpicture}
\caption{The core defect and its structural remedy: fail-open generation fills knowledge gaps with plausible fabrication; fail-closed retrieval reports them as auditable absence.}
\label{fig:fail-open-closed}
\end{figure}

An alternative framing---\textit{Synthesized Intelligence}---shifts the design objective. Synthesis here means deliberate assembly: representations and operations that are compiled rather than emergent, inspectable rather than opaque, reversible rather than entangled, and compositional rather than diffuse. The goal is not to simulate the appearance of intelligence but to construct its substance from components whose behavior can be audited and whose outputs remain grounded, with abstention---not invention---as the designed response to missing knowledge (Fig.~\ref{fig:fail-open-closed}).

\section{Historical Foundations: From Logical Neurons to Statistical Engines}
\label{sec:history}

The intellectual lineage begins earlier than Dartmouth, and it begins---ironically---with logic. In 1943, Warren McCulloch and Walter Pitts modeled the neuron as a thresholded logical unit and proved that networks of such units could realize any expression of propositional calculus~\cite{mcculloch1943}. The founding artifact of neural computation was a symbolic device: determinate, compositional, and analyzable. The field's original neuron was closer in spirit to a logic gate than to a stochastic parrot.

Frank Rosenblatt's Perceptron (first simulated in 1957; the Mark~I hardware demonstrated 1958--1960) introduced the second thread: statistical adaptation from examples~\cite{rosenblatt1958}. From that moment the field carried a productive tension between symbolic guarantees and data-driven learning. Minsky and Papert's analysis of the perceptron's representational limits redirected a generation toward symbolic AI~\cite{minsky1969}; the backpropagation renaissance swung the pendulum back~\cite{rumelhart1986}; and the transformer architecture~\cite{vaswani2017}, scaled by the discovery that loss follows smooth power laws in data and parameters~\cite{brown2020}, settled the question of which thread would dominate. Post-training---reinforcement learning from human feedback~\cite{ouyang2022}, constitutional and AI-feedback methods~\cite{bai2022}, and preference optimization---then shaped these predictive engines into usable assistants.

The settlement, however, was a trade, not a victory. Statistical adaptation won perception, fluency, and breadth. The casualties were precisely the properties the McCulloch--Pitts lineage had promised: determinate behavior, compositional structure with explicit variable binding, and the ability to point at a piece of knowledge and change it. Deep networks have no native mechanism for binding---for representing that \textit{this} role is filled by \textit{that} entity---a deficit now recognized as a structural limitation rather than a training artifact~\cite{greff2020}. Knowledge in a trained network is diffused across billions of entangled parameters: adding a fact risks catastrophic interference with existing ones~\cite{mccloskey1989,kirkpatrick2017}, and targeted editing methods, while ingenious, produce ripple effects and collateral damage that resist containment~\cite{meng2022,cohen2024}. The dominant paradigm is superb at absorbing regularities and structurally poor at knowing, revising, and refusing.

\begin{grounding}{the fact with no address}
Suppose a deployed model asserts an outdated CEO for a company. Model-editing methods can locate and rewrite the weight directions carrying the direct association~\cite{meng2022}---and the direct query now answers correctly. But the entailed facts do not follow: questions phrased differently, questions about what the new CEO previously ran, or multi-hop questions routed through the old answer frequently still surface the stale executive, while unrelated associations are sometimes damaged in passing~\cite{cohen2024}. The fact was never stored anywhere; it was a statistical tendency smeared across parameters. One cannot cleanly edit what has no address. In a synthesized substrate the same update is one subtraction and one superposition, and a re-query verifies the change---including every phrasing that routes through the same bound record.
\end{grounding}

\section{Human Intelligence and the Fallibility of Memory}
\label{sec:human-memory}

A useful corrective comes from examining the reference standard itself. Human memory is not a recording device; it is reconstructive. Bartlett's classic studies showed that recall regenerates an experience under the influence of schemas, expectations, and current goals, systematically normalizing the unfamiliar toward the expected~\cite{bartlett1932}. Loftus and Palmer demonstrated that the mere wording of a question---``smashed'' versus ``hit''---alters both reported speed estimates and downstream false memories of an event~\cite{loftus1974}. Entire fictitious autobiographical episodes can be implanted through suggestion~\cite{loftus2005}.

The forensic literature extends these findings from the laboratory to the street. Studies of witnesses to actual bank robberies find that memories are shaped by emotional arousal and role---victims and bystanders remember differently---and that witnesses diverge on order of events, physical descriptions, and peripheral details even when central details are retained~\cite{christianson1993}. A case study of witnesses to a real shooting found accuracy higher than laboratory pessimism predicted, yet still unmistakably reconstructive, with schema-consistent intrusions~\cite{yuille1986}. The modern synthesis is nuanced: confidence expressed at a first, uncontaminated test is meaningfully diagnostic of accuracy, but confidence at trial---after rehearsal, feedback, and reconstruction---is not~\cite{wixted2017}. Memory distortion is systematic enough that its principal varieties have been catalogued as the ``seven sins'' of memory~\cite{schacter2001}.

\begin{grounding}{the schema supplies the gun}
Ask five witnesses to the same robbery what happened, and the divergences are not random noise---they are script-shaped. A witness who never saw a weapon may nonetheless report one, because ``what a robbery looks like'' includes a gun; another confidently reorders events into the canonical hold-up sequence~\cite{bartlett1932,christianson1993}. This is precisely the mechanism of LLM hallucination: a gap in the record, filled by the most statistically typical content for the context. The witness and the model are both running plausible continuation. The difference is that legal systems cross-examine witnesses.
\end{grounding}

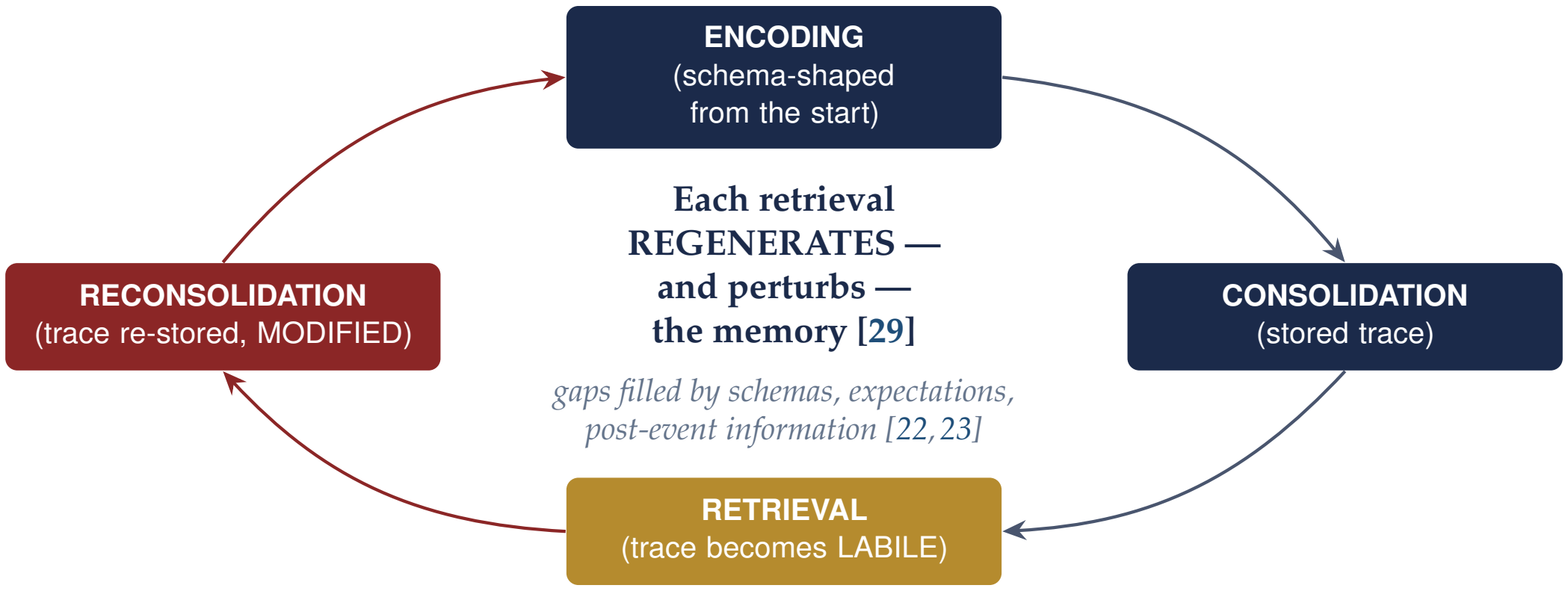
\begin{figure}[t]
\centering
\begin{tikzpicture}[
  box/.style={rectangle, rounded corners=3pt, text width=3.5cm, minimum height=0.95cm, align=center, font=\scriptsize\sffamily, text=white, inner sep=5pt},
  arr/.style={-{Stealth[length=6pt,width=5pt]}, thick}
]
  \node[box, fill=siNavy] (enc) {\textbf{ENCODING}\\(schema-shaped from the start)};
  \node[box, fill=siNavy, below right=1.0cm and 1.1cm of enc] (con) {\textbf{CONSOLIDATION}\\(stored trace)};
  \node[box, fill=siGold, below=2.9cm of enc] (ret) {\textbf{RETRIEVAL}\\(trace becomes LABILE)};
  \node[box, fill=siRed, below left=1.0cm and 1.1cm of enc] (rec) {\textbf{RECONSOLIDATION}\\(trace re-stored, MODIFIED)};

  \node[align=center, font=\footnotesize\bfseries\color{siNavy}] at ($(enc)!0.42!(ret)$)
    {Each retrieval\\REGENERATES ---\\and perturbs ---\\the memory~\cite{nader2000}};
  \node[align=center, font=\scriptsize\itshape\color{siSlate}] at ($(enc)!0.74!(ret)$)
    {gaps filled by schemas, expectations,\\post-event information~\cite{bartlett1932,loftus1974}};

  \draw[arr, color=siNavy!80] (enc.east) to[bend left=22] (con.north);
  \draw[arr, color=siNavy!80] (con.south) to[bend left=22] (ret.east);
  \draw[arr, color=siRed] (ret.west) to[bend left=22] (rec.south);
  \draw[arr, color=siRed] (rec.north) to[bend left=22] (enc.west);
\end{tikzpicture}
\caption{The reconstructive memory cycle: retrieval renders the stored trace labile, and reconsolidation re-stores a modified version. Human recall is generative by mechanism, not merely by analogy.}
\label{fig:memory-cycle}
\end{figure}

Neuroscience has since supplied a mechanism for what was once metaphor. Reactivating a consolidated memory returns it to a labile state that requires active reconsolidation; the act of retrieval physically re-opens the trace to modification~\cite{nader2000}. The Heisenberg-like character of remembering---observation perturbs the observed---is not a poetic flourish but a documented molecular process. Each retrieval is generative, not reproductive (Fig.~\ref{fig:memory-cycle}).

The lesson for machine intelligence is double-edged. First, human episodic memory is powerful yet profoundly non-deterministic and non-veridical, which undermines any assumption that scaling the statistical imitation of human-generated data converges on trustworthy cognition: an imitator of a confabulating source inherits the confabulation and adds its own. LLM hallucination is, in a precise sense, machine confabulation---fluent gap-filling with schema-consistent content---but stripped of the embodied stakes, social accountability, and metacognitive hedging that partially discipline the human version. Second, and more constructively: biology demonstrates that reconstructive memory is a design choice with trade-offs, not a law of nature for engineered systems. A machine substrate is free to keep what evolution could not afford---exact, addressable, provenance-carrying storage---while borrowing what evolution got right: high-dimensional distributed representation, robustness to noise, and content-addressable retrieval. That combination is exactly the territory of Vector Symbolic Architectures.

\section{Vector Symbolic Architectures and the Pursuit of Deterministic Representation}
\label{sec:vsa}

Vector Symbolic Architectures (VSA), also known as Hyperdimensional Computing (HDC), constitute a family of computational models in which symbols, attributes, and entire data structures are encoded as high-dimensional vectors---hypervectors---typically of thousands of dimensions. The lineage runs from Smolensky's tensor-product variable binding~\cite{smolensky1990}, through Plate's Holographic Reduced Representations, which compressed tensor binding back into fixed dimensionality via circular convolution~\cite{plate1995,plate2003}, Kanerva's Sparse Distributed Memory and subsequent synthesis of hyperdimensional computing~\cite{kanerva1988,kanerva2009}, and Gayler's articulation of VSA as a direct answer to Jackendoff's challenges for a neurally plausible account of compositional cognition~\cite{gayler2003}. Sparse binary and sparse ternary variants---context-dependent thinning~\cite{rachkovskij2001}, sparse block codes~\cite{laiho2015}, and sparse variable binding with theoretical guarantees~\cite{frady2023}---extend the family toward memory- and energy-efficient regimes. Comprehensive surveys now map the model space, its capacity theory, and its applications~\cite{kleyko2022,kleyko2023,schlegel2022,thomas2021}.

\subsection{The Algebra}
\label{sec:algebra}

Three operations, closed over the vector space, suffice to build arbitrary structure:
\begin{itemize}[leftmargin=1.4em,itemsep=3pt]
  \item \textbf{Bundling} (superposition; element-wise addition or majority) composes a set: the bundle is similar to each of its members, enabling computation in superposition---many items simultaneously present in one vector and individually recoverable.
  \item \textbf{Binding} (element-wise multiplication, circular convolution, or permutation-based association) composes role--filler pairs: the bound vector is dissimilar to both operands, and the operation is invertible, so structure can be queried by unbinding.
  \item \textbf{Permutation} provides ordering and protection: sequences, nesting, and quotation are expressed by deterministic, exactly invertible coordinate rearrangement.
\end{itemize}

Two mathematical facts make the scheme work. First, concentration of measure: in high dimensions, independently drawn random vectors are quasi-orthogonal with overwhelming probability, so a vocabulary of millions of atomic symbols coexists with negligible mutual interference. Second, the operations preserve dimensionality, so structures of arbitrary depth---records, graphs, sequences, key--value stores---live in the same fixed-width space and remain subject to the same similarity search. Capacity is not unlimited---crosstalk noise grows with superposition load, and the retrieval regime is characterized by precise information-theoretic bounds~\cite{thomas2021,frady2018}---but it is analyzable, which is precisely the point. A VSA system's failure modes are theorems, not surprises.

\begin{grounding}{orthogonality by the numbers}
Draw two random bipolar vectors in $D = 10{,}000$ dimensions. Their cosine similarity concentrates at $0$ with standard deviation $1/\sqrt{D} = 0.01$, so an accidental similarity of even $0.10$ sits ten standard deviations out. By contrast, a genuine unbinding match scales as $\approx 1/\sqrt{N}$ for a record superposing $N$ role--filler pairs: it scores roughly $0.50\text{--}0.71$ for small records ($N = 2\text{--}4$ pairs) and $0.29\text{--}0.47$ for records of $N = 5\text{--}10$ pairs---still more than $28\sigma$ above the noise floor (measured directly in Section~\ref{sec:exp-honesty}). The gap between signal and chance is not tuned; it is a consequence of the geometry~\cite{kanerva2009,thomas2021}. This is what ``deterministic retrieval'' means operationally: the decision threshold separating ``found'' from ``absent'' can be set with a computable false-positive rate, the way an engineer sets a noise margin in a digital circuit.
\end{grounding}

\begin{figure}[t]
\centering
\begin{tikzpicture}[
  atom/.style={rectangle, rounded corners=3pt, minimum width=1.85cm, minimum height=0.72cm, align=center, font=\scriptsize\bfseries\sffamily, text=white},
  rec/.style={rectangle, rounded corners=3pt, text width=3.9cm, minimum height=1.25cm, align=center, font=\scriptsize\sffamily, text=white, fill=siSlate, inner sep=6pt},
  qry/.style={rectangle, rounded corners=3pt, text width=4.6cm, minimum height=0.85cm, align=center, font=\scriptsize\sffamily, text=siNavy, fill=siCream, draw=siRule, thick, inner sep=5pt},
  cln/.style={rectangle, rounded corners=3pt, text width=4.6cm, minimum height=0.82cm, align=center, font=\scriptsize\bfseries\sffamily, text=white, fill=siGreen, inner sep=5pt},
  callout/.style={rectangle, rounded corners=3pt, text width=3.75cm, align=center, font=\scriptsize, text=siNavy, fill=white, draw=siRule, thick, inner sep=7pt},
  arr/.style={-{Stealth[length=6pt,width=4.5pt]}, thick}
]
  \node[font=\footnotesize\bfseries\color{siNavy}] (title) at (5.6, 4.75)
    {Encoding one record --- FRANCE:\; \texttt{capital = Paris},\; \texttt{currency = euro}};

  \node[font=\scriptsize\itshape\color{siSlate}] (rlab) at (1.55, 4.15) {roles (random hypervectors, $D = 10{,}000$)};
  \node[atom, fill=siNavy] (r1) at (0.55, 3.55) {CAPITAL};
  \node[atom, fill=siNavy] (r2) at (2.55, 3.55) {CURRENCY};
  \node[font=\scriptsize\color{siNavy}] at (1.55, 2.95) {$\otimes$\; bind};
  \node[font=\scriptsize\itshape\color{siSlate}] at (1.55, 2.58) {fillers};
  \node[atom, fill=siGold] (f1) at (0.55, 2.00) {PARIS};
  \node[atom, fill=siGold] (f2) at (2.55, 2.00) {EURO};

  \node[rec] (bundle) at (6.3, 2.85)
    {\textbf{$R = \text{CAPITAL}\otimes\text{PARIS}$}\\[2pt]
     \textbf{$+\;\text{CURRENCY}\otimes\text{EURO}$}\\[2pt]
     (one fixed-width vector)};

  \node[qry] (query) at (6.3, 1.15)
    {\textbf{Query: unbind}\; $\text{CAPITAL}^{-1} \otimes R$\\[2pt]
     $\rightarrow\; \approx \text{PARIS} \;+\; \text{crosstalk noise}$};
  \node[cln] (clean) at (6.3, -0.35)
    {Cleanup (item memory, nearest neighbor)\\[1pt]
     $\rightarrow\; \text{PARIS}$, exact};

  \node[font=\footnotesize\bfseries\color{siNavy}] (wtitle) at (11.15, 4.05) {Why it works};
  \node[callout, below=0.12cm of wtitle] (why) {
    Random vectors in $D = 10{,}000$:\\
    cosine similarity $\approx 0 \pm 0.01$\\
    (quasi-orthogonal by construction).\\[6pt]
    True match scales as $\approx 1/\sqrt{N}$\\
    ($0.50\text{--}0.71$ at $N = 2\text{--}4$;\\
    $0.29\text{--}0.47$ at $N = 5\text{--}10$).\\[6pt]
    Signal--noise separation is a\\
    theorem, not a hope~\cite{kanerva2009,thomas2021}.
  };

  \node[text width=3.95cm, align=center, font=\scriptsize\itshape\color{siNavy}, below=0.28cm of why] (analogy) {
    \textbf{Analogy for free:}\\
    ``What is the dollar of Mexico?''\\
    Unbind \textup{DOLLAR} from USA record,\\
    cleanup role, apply to Mexico $\rightarrow$ \textup{PESO}~\cite{kanerva2009}
  };

  \draw[arr, color=siNavy] (3.65, 2.85) -- (bundle.west);
  \draw[arr, color=siGold!90!black] (bundle.south) -- (query.north);
  \draw[arr, color=siGreen] (query.south) -- (clean.north);
\end{tikzpicture}
\caption{A worked VSA example: role--filler binding, superposition into one record, and exact recovery by unbinding plus cleanup. Quasi-orthogonality makes signal--noise separation a provable geometric property.}
\label{fig:vsa-example}
\end{figure}
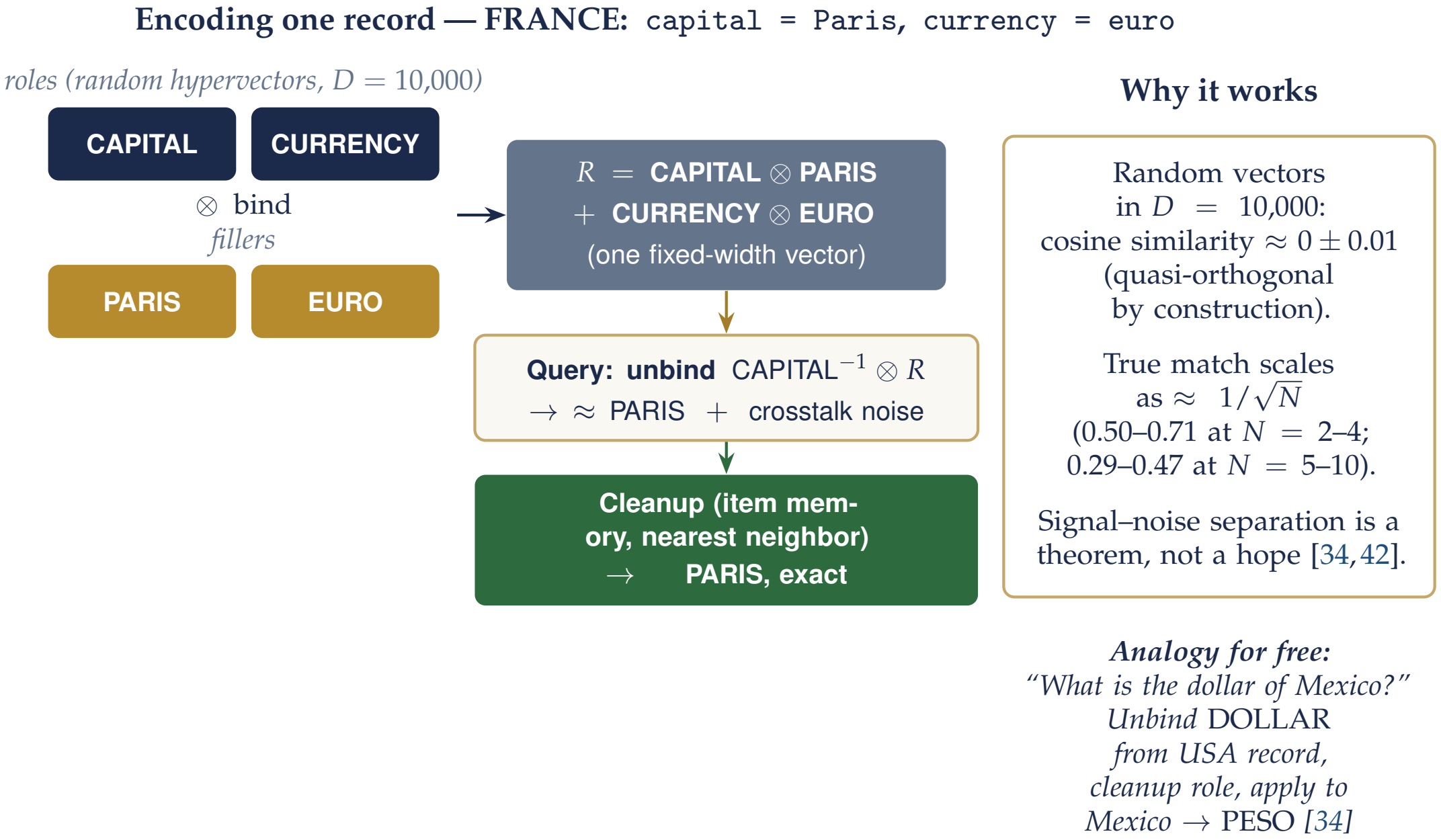

Figure~\ref{fig:vsa-example} makes the machinery concrete with a single record. Two role--filler pairs---capital bound to Paris, currency bound to euro---are superposed into one fixed-width hypervector $R$. Querying the record is algebra, not search-and-generate: unbinding the \textsc{capital} role from $R$ yields a vector close to \textsc{paris} plus crosstalk noise, and a nearest-neighbor pass through the item memory recovers \textsc{paris} exactly. The same algebra yields analogy---Kanerva's classic ``dollar of Mexico'' question resolves to \textsc{peso} by unbinding the role from one country's record and applying it to another's~\cite{kanerva2009}---and the answer arrives with its derivation attached: which record, which role, what similarity score. Nothing in the pipeline can output a filler that was never stored.

\subsection{The Neuro-Vector-Symbolic Synthesis}
\label{sec:nvsa}

IBM Research has been a principal contributor to the hybrid program. The neuro-vector-symbolic architecture (NVSA) of Hersche and colleagues uses hypervectors as a common language between a neural perception front-end and a vector-symbolic reasoning back-end, addressing simultaneously the binding problem of neural networks and the exhaustive-search problem of classical symbolic AI. On the Raven's Progressive Matrices abstract-reasoning benchmarks, end-to-end NVSA reached a then-record $87.7\%$ average accuracy on RAVEN and $88.1\%$ on I-RAVEN, while executing the probabilistic reasoning two orders of magnitude faster than functionally equivalent symbolic search~\cite{hersche2023}. Companion work demonstrated that the expensive factorization of bound representations can be executed in analog in-memory hardware~\cite{langenegger2023}, building on earlier demonstrations of complete hyperdimensional pipelines in memristive in-memory computing~\cite{karunaratne2020} and of memory-augmented neural networks using hyperdimensional item memories for robust few-shot learning~\cite{karunaratne2021}.

A 2026 follow-up sharpens the contrast with the dominant paradigm directly. When the perception problem is removed entirely---visual attributes handed to the model as clean text, an oracle front-end---GPT-4-class and Llama-3-class models still fail to solve the arithmetic rule structure of I-RAVEN reliably, while the neuro-symbolic approach does; the deficit lies in executing systematic rules, not in seeing~\cite{hersche2026}. This is the binding and compositionality gap made measurable: fluency without structure.

\begin{grounding}{distilling the NVSA result}
Read the benchmark numbers as an engineering statement, not a leaderboard entry. Two orders of magnitude faster than symbolic search means the combinatorial rule-space exploration that makes classical symbolic AI intractable was replaced by algebra on superposed vectors---probabilistic inference executed as a handful of vector operations~\cite{hersche2023}. And the 2026 oracle-perception experiment isolates the variable that matters: given identical, perfectly clean symbolic inputs, the statistical generator still cannot reliably execute an arithmetic progression rule that the vector-symbolic machinery executes by construction~\cite{hersche2026}. Perception was never the bottleneck. Binding was.
\end{grounding}

\subsection{Why This Substrate Is Different in Kind}
\label{sec:different-in-kind}

The decisive property is where knowledge lives. In a neural network, a fact is a diffuse perturbation of billions of shared weights, addressable only statistically. In a VSA memory, a fact is a constructed object: a bound, superposed, stored structure with an address, a provenance, and an algebraic relationship to every query that can reach it. From this single difference the desired properties follow. Addition is superposition. Deletion is subtraction or re-binding---surgical, local, and complete. Query is unbinding plus nearest-neighbor search, and a query that finds nothing returns nothing: the system fails closed, reporting absence rather than synthesizing presence. Encoding, storage, and retrieval are deterministic given the same inputs and codebooks, so behavior is repeatable, testable, and auditable. None of this is speculative; it is the ordinary operating regime of the architecture, which I now verify quantitatively.

\section{Empirical Evaluation}
\label{sec:empirical}

To test the architectural claims of Section~\ref{sec:vsa} directly while keeping the evaluation fully reproducible and independent of any proprietary implementation, every experiment below uses only the textbook bipolar Multiply--Add--Permute (MAP) algebra~\cite{kanerva2009,gayler2003,schlegel2022}: atomic symbols are i.i.d.\ random vectors in $\{-1, +1\}^D$, binding is element-wise multiplication (which is self-inverse), bundling is element-wise addition, and retrieval is cosine cleanup against an item memory. Bundles are maintained as un-normalized integer sums so that insertion and subtraction are exact linear operations. I evaluate $D \in \{1{,}000, 4{,}000, 10{,}000\}$, with $D = 10{,}000$ as the primary setting of Section~\ref{sec:algebra}, and fix the decision threshold in advance to the grounding-example value $\tau = 0.10$ ($10\sigma$ above chance at $D = 10{,}000$, where $\sigma = 1/\sqrt{D} = 0.01$). All randomness is drawn from fixed seeds (base seed \texttt{20261223}).

Four experiments map directly onto the four properties claimed for Synthesized Intelligence: honesty through calibrated abstention (Section~\ref{sec:exp-honesty}), compositional capability (Section~\ref{sec:exp-capability}), determinism with surgical editability (Section~\ref{sec:exp-editability}), and efficiency on commodity CPUs (Section~\ref{sec:exp-efficiency}). Consistent with the scope of this paper, these experiments validate the VSA substrate's geometric, capacity, editability, and runtime properties directly; the contrast with statistical language models remains grounded in the formal impossibility theorems of Section~\ref{sec:why-artificial}~\cite{kalai2024,kalai2025,xu2024,kleinberg2024,kalavasis2025} rather than an ad-hoc empirical race on a synthetic store.

\subsection{Honesty: Calibrated Abstention and Zero Fabrication}
\label{sec:exp-honesty}

\textbf{Setup.} A store of $400$ records holds $2{,}968$ role--filler pairs. Each record binds between $5$ and $10$ distinct roles, drawn from $12$ role symbols, to fillers drawn from a codebook of $V = 2{,}500$ symbols ($D = 10{,}000$). Three classes of $1{,}000$ queries each are issued: \textit{stored} queries ask for a role that the target record contains; \textit{absent} queries ask for a role symbol that appears nowhere in the store; and \textit{near-miss} queries ask for a valid role symbol that exists elsewhere in the store but is missing from the queried record. A query asserts the top codebook item if its cosine similarity is at least $\tau = 0.10$, and otherwise abstains and reports absence.

\begin{figure}[t]
  \centering
  \includegraphics[width=0.88\textwidth]{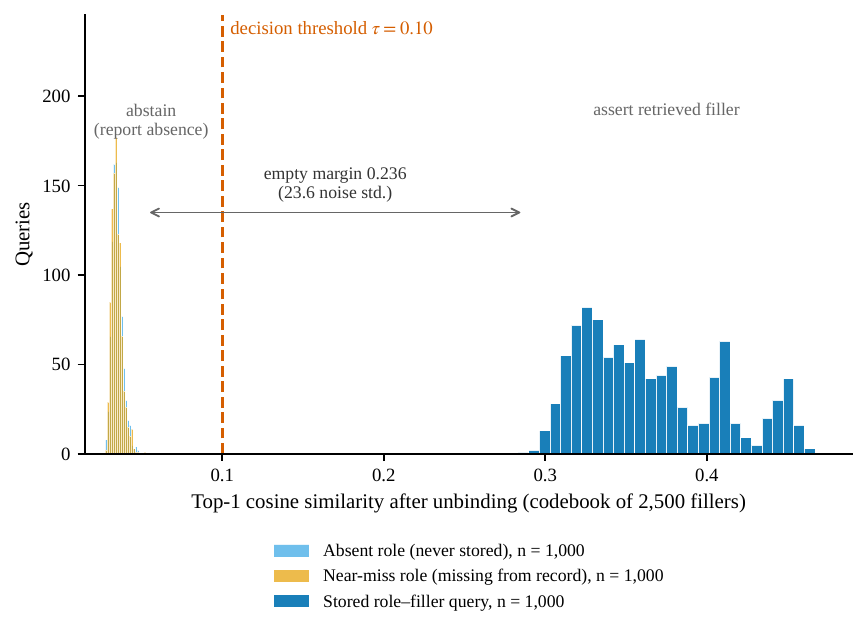}
  \caption{Calibrated abstention at $D = 10{,}000$ (codebook $V = 2{,}500$). Top-1 cosine similarity after unbinding for $1{,}000$ stored queries, $1{,}000$ absent-role queries, and $1{,}000$ near-miss queries. Absent and near-miss distributions overlap at the noise floor ($\approx 0.035$), while every stored query exceeds $0.287$. The pre-fixed threshold $\tau = 0.10$ sits inside an empty margin of $0.236$ ($23.6\sigma$), yielding zero fabrications.}
  \label{fig:exp-abstention}
\end{figure}

\textbf{Results.} The three score distributions separate completely (Fig.~\ref{fig:exp-abstention}, Table~\ref{tab:abstention}). Stored queries produce top-1 similarities between $0.288$ and $0.467$ (mean $0.365$), matching the theoretical expectation of roughly $1/\sqrt{M}$ for records of $M \in [5, 10]$ pairs~\cite{thomas2021,frady2018}. Absent and near-miss queries remain at the noise floor, with maxima of $0.049$ and $0.052$. The empty margin between the weakest true match and the strongest negative is $0.236$, or $23.6$ noise standard deviations, with gap midpoint $0.170$. At the pre-fixed threshold $\tau = 0.10$, all $1{,}000$ stored queries are answered correctly and $0$ of the $2{,}000$ absent or near-miss queries trigger an assertion: fabrication rate is $0.0\%$, abstention accuracy is $100.0\%$, and precision, recall, and $F_1$ are all $1.000$. By Hoeffding's concentration inequality and a union bound over the codebook~\cite{thomas2021}, the probability of a spurious assertion per query is bounded above by $V \exp(-\tau^2 D / 2) = 2{,}500 \cdot e^{-50} \approx 4.8 \times 10^{-19}$. The threshold is not fitted to the data; it is derived from the geometry, and every measurement falls cleanly inside the bound it certifies.

\begin{table}[t]
  \centering
  \caption{Abstention benchmark at $D = 10{,}000$, $\tau = 0.10$ ($1{,}000$ queries per class; codebook $V = 2{,}500$).}
  \label{tab:abstention}
  \footnotesize
  \setlength{\tabcolsep}{4.5pt}
  \begin{tabular}{@{}lrrrrrrl@{}}
    \toprule
    Query class & $n$ & Mean sim. & Std. & Min & Max & Asserted & Abstained \\
    \midrule
    Stored role--filler & 1,000 & 0.3648 & 0.0433 & 0.2878 & 0.4667 & 1,000 (all correct) & 0 \\
    Absent role (never stored) & 1,000 & 0.0351 & 0.0033 & 0.0280 & 0.0485 & 0 & 1,000 \\
    Near-miss role (missing) & 1,000 & 0.0348 & 0.0033 & 0.0280 & 0.0521 & 0 & 1,000 \\
    \midrule
    \multicolumn{4}{@{}l}{\textbf{Summary metric}} & \multicolumn{4}{r@{}}{\textbf{Value}} \\
    \midrule
    \multicolumn{4}{@{}l}{Empty separation margin (min.\ stored $-$ max.\ negative)} & \multicolumn{4}{r@{}}{0.2357 ($23.57\sigma$)} \\
    \multicolumn{4}{@{}l}{Midpoint of separating gap} & \multicolumn{4}{r@{}}{0.1699} \\
    \multicolumn{4}{@{}l}{Union bound on false positives per query at $\tau = 0.10$} & \multicolumn{4}{r@{}}{$4.8 \times 10^{-19}$} \\
    \multicolumn{4}{@{}l}{Fabrication rate / Abstention accuracy (absent \& near-miss)} & \multicolumn{4}{r@{}}{0.0\% / 100.0\%} \\
    \multicolumn{4}{@{}l}{Precision / Recall / $F_1$} & \multicolumn{4}{r@{}}{1.000 / 1.000 / 1.000} \\
    \bottomrule
  \end{tabular}
\end{table}

\subsection{Capability: Capacity and Compositional Analogy}
\label{sec:exp-capability}

\textbf{Setup.} Superposition load $N$---the number of role--filler pairs bundled into a single record---is swept across $13$ values from $5$ to $1{,}000$ at each of $D \in \{1{,}000, 4{,}000, 10{,}000\}$, with a cleanup codebook of $1{,}000$ symbols. Exact unbinding accuracy is measured over $20$ independent bundles at each $(D, N)$. Relational analogy follows Kanerva's ``dollar of Mexico'' construction~\cite{kanerva2009} on $200$ country records: the cue filler (the currency of country $X$) is unbound from $X$'s record to estimate the currency role, and that estimate is applied to country $Y$'s record across all $39{,}800$ ordered pairs $(X, Y)$. I report two variants: \textit{direct two-hop}, in which the noisy role estimate is applied directly, and \textit{role-cleanup}, in which the intermediate role estimate is snapped to the nearest symbol in role memory before the second hop.

\begin{figure}[t]
  \centering
  \includegraphics[width=0.95\textwidth]{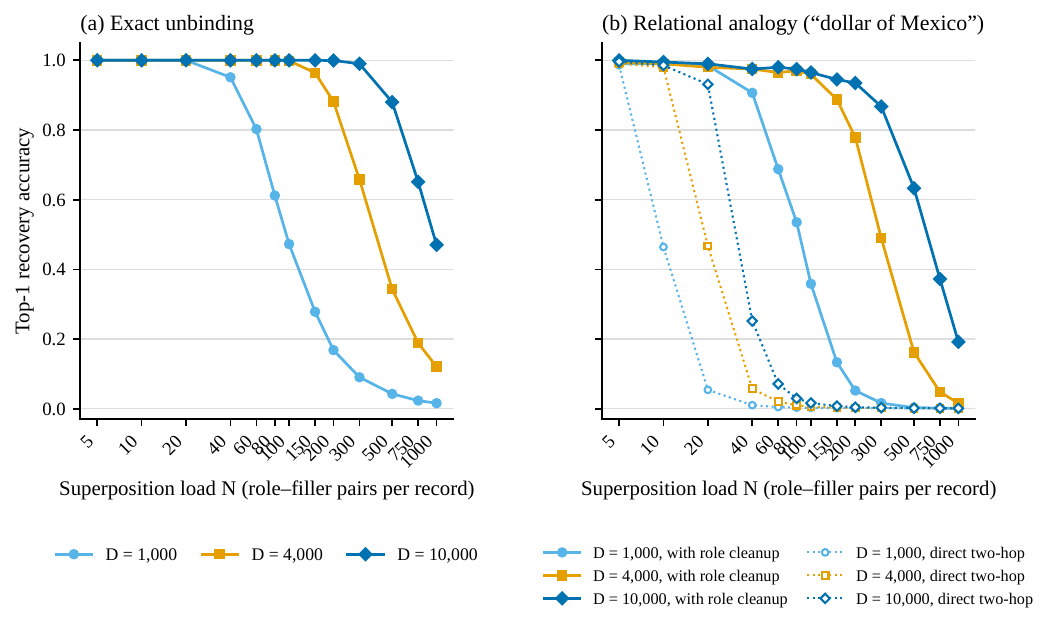}
  \caption{Capacity and compositional scaling across $D \in \{1{,}000, 4{,}000, 10{,}000\}$. (a)~Exact unbinding accuracy versus superposition load $N$. (b)~Two-hop relational analogy (``dollar of Mexico'') with intermediate role cleanup (solid) and without cleanup (dotted). Cleanup between compositional steps restores analogy accuracy to near the single-step unbinding curve.}
  \label{fig:exp-capacity}
\end{figure}

\textbf{Results.} Measured signal-to-noise ratios track the theoretical $\sqrt{D/N}$ law closely at every load and dimension (Table~\ref{tab:snr}); at $D = 10{,}000$ and $N = 100$, measured SNR is $9.99$ against a predicted $10.00$. Exact unbinding stays at or above $99\%$ up to $N = 20$, $100$, and $300$ for $D = 1{,}000$, $4{,}000$, and $10{,}000$ respectively, degrading gracefully beyond those loads (Fig.~\ref{fig:exp-capacity}a, Table~\ref{tab:capacity}). With intermediate role cleanup, two-hop analogy tracks single-step unbinding, holding at or above $93.5\%$ up to $N = 200$ at $D = 10{,}000$. By contrast, the direct two-hop variant collapses much earlier ($25.2\%$ by $N = 40$ at $D = 10{,}000$): without cleanup, crosstalk compounds across hops and usable capacity shrinks toward the square root of single-hop capacity. Reporting both curves makes the architectural role of cleanup gates explicit: cleanup between compositional steps is what keeps multi-hop algebra accurate, and when load exceeds capacity, failures are graded and detectable via low similarity rather than silent fabrications.

\begin{table}[t]
  \centering
  \caption{Top-1 recovery accuracy (\%) versus superposition load $N$ across three dimensions $D$.}
  \label{tab:capacity}
  \footnotesize
  \setlength{\tabcolsep}{4.5pt}
  \begin{tabular}{@{}r rrr rrr rrr@{}}
    \toprule
    & \multicolumn{3}{c}{Exact unbinding} & \multicolumn{3}{c}{Analogy (role cleanup)} & \multicolumn{3}{c}{Analogy (direct two-hop)} \\
    \cmidrule(lr){2-4}\cmidrule(lr){5-7}\cmidrule(lr){8-10}
    $N$ & $D{=}1\text{k}$ & $D{=}4\text{k}$ & $D{=}10\text{k}$ & $D{=}1\text{k}$ & $D{=}4\text{k}$ & $D{=}10\text{k}$ & $D{=}1\text{k}$ & $D{=}4\text{k}$ & $D{=}10\text{k}$ \\
    \midrule
    5    & 100.0 & 100.0 & 100.0 & 99.0 & 99.5 & 100.0 & 98.6 & 99.1 & 99.6 \\
    10   & 100.0 & 100.0 & 100.0 & 99.0 & 99.0 &  99.5 & 46.4 & 98.0 & 98.6 \\
    20   & 100.0 & 100.0 & 100.0 & 98.5 & 98.0 &  99.0 &  5.4 & 46.7 & 93.1 \\
    40   &  95.1 & 100.0 & 100.0 & 90.7 & 97.5 &  97.5 &  1.0 &  5.8 & 25.2 \\
    60   &  80.2 & 100.0 & 100.0 & 68.8 & 96.5 &  98.0 &  0.5 &  2.0 &  7.1 \\
    80   &  61.2 & 100.0 & 100.0 & 53.5 & 97.0 &  97.5 &  0.3 &  1.0 &  3.0 \\
    100  &  47.2 &  99.9 & 100.0 & 35.9 & 96.0 &  96.5 &  0.3 &  0.6 &  1.6 \\
    150  &  27.8 &  96.4 & 100.0 & 13.3 & 88.7 &  94.5 &  0.2 &  0.3 &  0.8 \\
    200  &  16.8 &  88.1 & 100.0 &  5.2 & 77.9 &  93.5 &  0.2 &  0.2 &  0.4 \\
    300  &   9.0 &  65.8 &  99.0 &  1.6 & 48.9 &  86.7 &  0.2 &  0.2 &  0.3 \\
    500  &   4.3 &  34.3 &  88.0 &  0.3 & 16.2 &  63.3 &  0.1 &  0.1 &  0.2 \\
    750  &   2.3 &  18.9 &  65.1 &  0.2 &  4.8 &  37.2 &  0.1 &  0.1 &  0.1 \\
    1000 &   1.6 &  12.1 &  47.0 &  0.1 &  1.6 &  19.2 &  0.1 &  0.1 &  0.1 \\
    \bottomrule
  \end{tabular}
\end{table}

\begin{table}[t]
  \centering
  \caption{Unbinding signal-to-noise ratio: measured versus theoretical $\sqrt{D/N}$.}
  \label{tab:snr}
  \footnotesize
  \begin{tabular}{@{}rccc@{\qquad}rccc@{}}
    \toprule
    $N$ & $D = 1{,}000$ & $D = 4{,}000$ & $D = 10{,}000$ & $N$ & $D = 1{,}000$ & $D = 4{,}000$ & $D = 10{,}000$ \\
    \midrule
    5   & 14.28 / 14.14 & 28.40 / 28.28 & 44.74 / 44.72 & 150  & 2.60 / 2.58 & 5.15 / 5.16 & 8.14 / 8.16 \\
    10  & 10.01 / 10.00 & 19.98 / 20.00 & 31.65 / 31.62 & 200  & 2.25 / 2.24 & 4.49 / 4.47 & 7.07 / 7.07 \\
    20  &  7.07 /  7.07 & 14.13 / 14.14 & 22.42 / 22.36 & 300  & 1.81 / 1.83 & 3.65 / 3.65 & 5.78 / 5.77 \\
    40  &  5.00 /  5.00 & 10.04 / 10.00 & 15.77 / 15.81 & 500  & 1.42 / 1.41 & 2.82 / 2.83 & 4.48 / 4.47 \\
    60  &  4.10 /  4.08 &  8.19 /  8.16 & 12.91 / 12.91 & 750  & 1.15 / 1.15 & 2.30 / 2.31 & 3.65 / 3.65 \\
    80  &  3.54 /  3.54 &  7.05 /  7.07 & 11.15 / 11.18 & 1000 & 0.99 / 1.00 & 2.00 / 2.00 & 3.16 / 3.16 \\
    100 &  3.16 /  3.16 &  6.33 /  6.32 &  9.99 / 10.00 &      &             &             &             \\
    \bottomrule
  \end{tabular}
\end{table}

\subsection{Determinism and Surgical Editability}
\label{sec:exp-editability}

\textbf{Setup.} Two hundred records, each holding $10$ role--filler pairs, are stored at $D = 10{,}000$ with a filler codebook of $2{,}500$ symbols. For determinism, all $2{,}000$ stored facts are queried in $100$ identical passes, and the full output of each pass (top-1 similarity, retrieved index, and true-filler similarity) is hashed with SHA-256. For surgical editability, each record receives one insertion (adding the tenth fact to a nine-fact record), one in-place update (subtracting a role's old bound pair and adding the new bound pair), and one deletion (subtracting the bound pair). After every edit, I verify recovery of the targeted fact and measure collateral effects on all $1{,}800$ untouched facts.

\begin{figure}[t]
  \centering
  \includegraphics[width=0.92\textwidth]{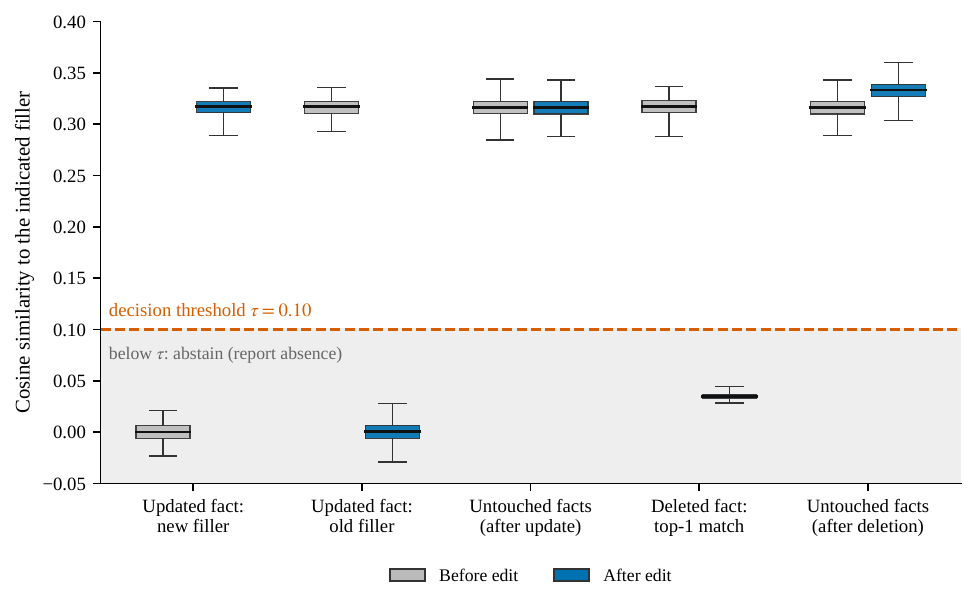}
  \caption{Surgical editability at $D = 10{,}000$ ($200$ records $\times$ $10$ facts). Cosine similarity before (grey) and after (blue) an edit for the updated fact's new and old fillers, untouched facts after update, the deleted fact's top-1 match, and untouched facts after deletion (boxes: IQR and median; whiskers: min--max). Updates swap fillers cleanly; deletions drop the role below $\tau = 0.10$; untouched facts remain unaffected.}
  \label{fig:exp-editability}
\end{figure}

\textbf{Results.} All $100$ passes yield one identical SHA-256 digest with maximum absolute difference $0$: retrieval is bit-exact, with $100\%$ baseline accuracy. Every insertion ($200/200$), update ($200/200$), and deletion ($200/200$) succeeds: inserted and updated facts are recovered at $100\%$, and every deleted role drops into the noise band ($0.028\text{--}0.044 < \tau$), triggering exact abstention (Fig.~\ref{fig:exp-editability}, Table~\ref{tab:editability}). Across all three edit classes, all $1{,}800$ untouched facts retain their exact answers ($100\%$ collateral accuracy, $100\%$ identical answers). Untouched-fact similarities shift only slightly due to the change in bundle norm---mean absolute drift $0.0171$ for insertion and deletion and $0.0034$ for update, with worst-case drift $0.0288$---remaining far above $\tau$. Median edit latencies are $11.8\,\mu\text{s}$ (insertion), $25.5\,\mu\text{s}$ (update), and $18.6\,\mu\text{s}$ (deletion).

\begin{table}[t]
  \centering
  \caption{Determinism and surgical editability at $D = 10{,}000$ ($200$ records $\times$ $10$ facts).}
  \label{tab:editability}
  \scriptsize
  \setlength{\tabcolsep}{4pt}
  \begin{tabular}{@{}lrlcccc@{}}
    \toprule
    Test & Count & Target outcome & Untouched & Mean drift & Max drift & p50 / p99 ($\mu$s) \\
    \midrule
    Determinism & 100 passes & 1 unique SHA-256 (bit-exact, 100\%) & --- & --- & --- & --- \\
    Insertion & 200 edits & Inserted fact recovered: 100\% & 100\% & 0.0171 & 0.0288 & 11.8 / 14.9 \\
    Update & 200 edits & New filler recovered: 100\% & 100\% & 0.0034 & 0.0134 & 25.5 / 37.7 \\
    Deletion & 200 edits & Deleted role $<\tau$ (absence): 100\% & 100\% & 0.0171 & 0.0267 & 18.6 / 29.9 \\
    \midrule
    \multicolumn{3}{@{}l}{\textbf{Similarity to indicated filler}} & \textbf{Before (mean)} & \textbf{After (mean)} & \multicolumn{2}{c@{}}{\textbf{After (min--max)}} \\
    \midrule
    \multicolumn{3}{@{}l}{Insertion: inserted filler} & $-0.0012$ & $0.3152$ & \multicolumn{2}{c@{}}{$0.2927\text{--}0.3406$} \\
    \multicolumn{3}{@{}l}{Update: new filler} & $-0.0000$ & $0.3164$ & \multicolumn{2}{c@{}}{$0.2888\text{--}0.3350$} \\
    \multicolumn{3}{@{}l}{Update: old filler} & $0.3166$ & $0.0003$ & \multicolumn{2}{c@{}}{$-0.0289\text{--}0.0280$} \\
    \multicolumn{3}{@{}l}{Deletion: deleted role (top-1 match)} & $0.3170$ & $0.0351$ & \multicolumn{2}{c@{}}{$0.0284\text{--}0.0444$} \\
    \bottomrule
  \end{tabular}
\end{table}

\subsection{Efficiency: CPU Latency and Memory Footprint}
\label{sec:exp-efficiency}

\textbf{Setup.} Single-operation latencies are measured at $D = 10{,}000$ with \texttt{perf\_counter\_ns} wall-clock timing: $2{,}000$ repetitions for bind, unbind, and $10$-vector bundling, and $300$ repetitions ($100$ for $V \ge 25{,}000$) for nearest-neighbor cleanup across codebooks of $V \in \{1{,}000, 5{,}000, 10{,}000, 25{,}000, 50{,}000\}$ symbols.

\begin{figure}[t]
  \centering
  \includegraphics[width=0.95\textwidth]{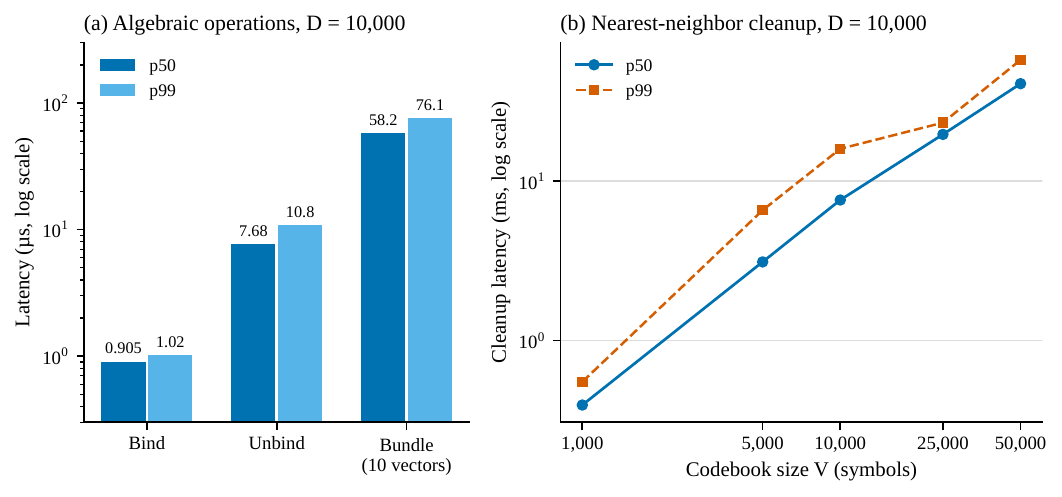}
  \caption{CPU latency at $D = 10{,}000$. (a)~Median (p50) and tail (p99) latency of bind, unbind, and $10$-vector bundling. (b)~Flat brute-force nearest-neighbor cleanup latency versus codebook size $V$ on log--log axes.}
  \label{fig:exp-latency}
\end{figure}

\textbf{Results.} Algebraic primitives are inexpensive on a commodity CPU (Fig.~\ref{fig:exp-latency}, Table~\ref{tab:latency}): median bind is $0.905\,\mu\text{s}$, unbind is $7.684\,\mu\text{s}$, and $10$-vector bundling is $58.2\,\mu\text{s}$. Nearest-neighbor cleanup---a dense matrix--vector product---dominates query latency and scales linearly with codebook size $V$, from $0.395\,\text{ms}$ (p50) at $V = 1{,}000$ to $7.60\,\text{ms}$ at $V = 10{,}000$ and $40.7\,\text{ms}$ at $V = 50{,}000$. Because flat brute-force cleanup is $O(VD)$, large-scale deployments with much larger vocabularies use partitioned or hierarchical codebooks, approximate nearest-neighbor indexing, or sparse representations to keep lookup sub-linear. In memory, a bipolar atom occupies $10{,}000$~bytes as \texttt{int8} ($1{,}250$~bytes bit-packed), and an un-normalized record bundle occupies $40{,}000$~bytes as \texttt{int32} ($20{,}000$~bytes as \texttt{int16}). Production sparse-ternary implementations can further reduce both memory footprint and compute cost.

\begin{table}[t]
  \centering
  \caption{CPU latency and memory footprint at $D = 10{,}000$.}
  \label{tab:latency}
  \scriptsize
  \setlength{\tabcolsep}{4pt}
  \begin{tabular}{@{}lrrr@{\quad}rrrr@{}}
    \toprule
    Operation & Reps & p50 ($\mu$s) & p99 ($\mu$s) & Cleanup $V$ & p50 ($\mu$s) & p99 ($\mu$s) & Memory (\texttt{int8}) \\
    \midrule
    Bind & 2,000 & 0.905 & 1.017 & 1,000 & 395.3 & 552.2 & 10 MB \\
    Unbind & 2,000 & 7.684 & 10.807 & 5,000 & 3,112.4 & 6,557.9 & 50 MB \\
    Bundle (10 vectors) & 2,000 & 58.221 & 76.150 & 10,000 & 7,599.6 & 15,899.7 & 100 MB \\
    Insertion (edit) & 200 & 11.785 & 14.922 & 25,000 & 19,565.0 & 23,181.3 & 250 MB \\
    Update (edit) & 200 & 25.458 & 37.677 & 50,000 & 40,657.8 & 57,256.0 & 500 MB \\
    Deletion (edit) & 200 & 18.585 & 29.878 & & & & \\
    \midrule
    \multicolumn{8}{@{}l}{\textbf{Footprint ($D = 10{,}000$):}\; Atom \texttt{int8}: $10{,}000$~B\; (bit-packed: $1{,}250$~B);\; Record bundle \texttt{int32}: $40{,}000$~B\; (\texttt{int16}: $20{,}000$~B).} \\
    \bottomrule
  \end{tabular}
\end{table}

\subsection{Environment, Reproducibility, and Scope}
\label{sec:exp-scope}

All experiments ran on a single-socket Intel Xeon CPU (8 cores, 16~GB RAM) under Debian GNU/Linux~13 (x86-64, kernel~6.12) using Python~3.13.5, NumPy~2.5.5 (OpenBLAS), and Matplotlib~3.11.2. Wall-clock latencies on a shared virtual machine should be read as order-of-magnitude figures for commodity CPUs; all accuracy, separation, capacity, and determinism results are fully determined by the fixed seeds.

An important architectural boundary deserves explicit statement. These experiments demonstrate that a VSA substrate eliminates \textit{retrieval and generation fabrication} over stored structure: it cannot invent a filler that was never bound into a record. It does \textit{not} eliminate upstream perception or extraction errors at the ingestion boundary. If a neural front-end misreads a document and binds an erroneous role--filler pair into memory, the substrate will deterministically return that erroneous fact when queried. What the substrate changes is the failure mode: because every bound record carries explicit provenance and an algebraic address, an upstream extraction error is auditable to its source and surgically correctable in microseconds (Table~\ref{tab:editability}), rather than silently fabricated or smeared across billions of weights.

\section{Comparative Analysis: Statistical Engines versus Synthesized Substrates}
\label{sec:comparison}

The comparison in Table~\ref{tab:comparison} is deliberately asymmetric in framing: it asks not which paradigm is ``smarter,'' but which properties each paradigm possesses by construction. Deep networks are unmatched perceptual and linguistic engines; the argument of this paper is about the substrate for memory, knowledge, and reasoning, where the profiles diverge sharply.

\begin{table}[t]
  \centering
  \caption{Structural comparison of statistical language models and vector-symbolic / neuro-symbolic substrates.}
  \label{tab:comparison}
  \footnotesize
  \renewcommand{\arraystretch}{1.22}
  \begin{tabularx}{\textwidth}{@{} >{\bfseries\raggedright\arraybackslash}p{2.5cm} >{\raggedright\arraybackslash}X >{\raggedright\arraybackslash}X @{}}
    \toprule
    Dimension & \textbf{Deep Neural Networks (LLMs)} & \textbf{Vector-Symbolic / Neuro-Symbolic} \\
    \midrule
    Core operation & Forward pass over learned weights; autoregressive continuation; gradient-based optimization and post-training (RLHF, DPO, constitutional methods) & Encoding into hypervectors plus an algebra of binding, bundling, and permutation; explicit query and unbinding over stored structures \\
    Where knowledge lives & Diffusely, in billions of entangled parameters; no addressable fact & In explicit, addressable data structures (codebooks, item memories, bound records) manipulable at run time \\
    Learning paradigm & Statistical optimization over massive corpora; expensive, global, and destructive to prior knowledge & Compile-style encoding plus lightweight adaptation; naturally incremental and continual-learning friendly \\
    Add / delete / update & Difficult: fine-tuning is imprecise, editing methods exhibit ripple effects and collateral damage~\cite{meng2022,cohen2024}; unlearning is an open problem & Native and surgical: superpose to add, subtract or re-bind to remove or revise (Section~\ref{sec:exp-editability}); no retraining pass \\
    Variable binding & No native mechanism; the binding problem is a recognized structural deficit~\cite{greff2020} & Binding is a primitive, invertible operation; role--filler structures, records, graphs, and sequences compose directly \\
    Determinism & Stochastic decoding; behavior varies across runs, contexts, and updates & Same encoded input and same query yield the exact same result; bit-exact and testable \\
    Auditability & Limited; interpretability is post hoc and partial & High: operations are algebraic, provenance is carried in the representation, and failures are inspectable \\
    Failure mode on missing knowledge & Fluent fabrication: plausible continuation is the objective, so gaps are filled~\cite{kalai2025} & Fail-closed retrieval: an absent structure returns a null or low-confidence result, not an invented one \\
    Perception & State of the art on raw sensory pattern extraction and language fluency & Delegated to neural front-ends; VSA supplies structure, memory, and reasoning over their outputs \\
    Energy \& hardware & HBM-bound matrix multiplication at data-center scale & Amenable to commodity CPU, sparse, and in-memory computation~\cite{langenegger2023,karunaratne2020} \\
    \bottomrule
  \end{tabularx}
\end{table}

\begin{grounding}{the right to be forgotten, twice}
A regulator orders a person's data removed from a deployed system. In the statistical paradigm this is ``machine unlearning''---an open research problem, because the person's influence is entangled with billions of parameters and no procedure can certify their removal without retraining from scratch. In the synthesized paradigm the order is a work ticket: subtract or re-bind every record carrying that person's identifier, then re-run the queries and attach the null results to the compliance report. One paradigm treats deletion as frontier research; the other treats it as an audited database operation. The difference is not cleverness. It is where the knowledge lives.
\end{grounding}

Honesty requires acknowledging the current limits of the right-hand column. VSA capacity is bounded and must be engineered against corpus scale; heavily superposed structures accumulate crosstalk noise; flat nearest-neighbor cleanup scales linearly with vocabulary size unless indexed or partitioned; perception and open-ended language fluency still require neural components (leaving an ingestion boundary that must be governed by provenance and verification); and the software and tooling ecosystem is a fraction of the deep-learning stack's maturity. These are real engineering constraints---but they are constraints of the analyzable kind, governed by known bounds, rather than emergent behaviors discovered in deployment. The two paradigms fail differently, and the difference in failure character is the argument: a system whose worst case is ``not found'' is categorically more trustworthy than one whose worst case is a confident fabrication.

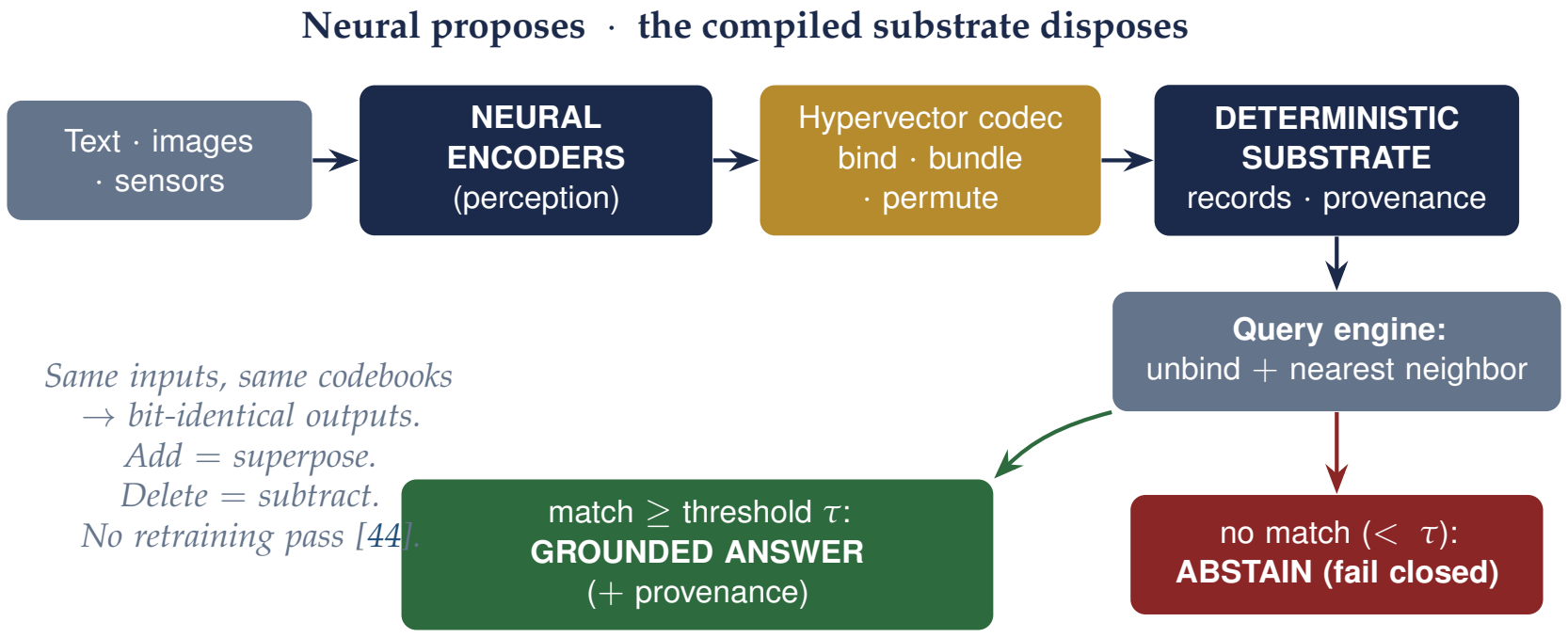
\begin{figure}[t]
\centering
\begin{tikzpicture}[
  scale=0.84, transform shape,
  blk/.style={rectangle, rounded corners=3pt, minimum height=1.0cm, align=center, font=\scriptsize\sffamily, text=white, inner sep=5pt},
  arr/.style={-{Stealth[length=6pt,width=4.5pt]}, thick}
]
  \node[font=\footnotesize\bfseries\color{siNavy}] at (6.0, 2.35) {Neural proposes $\;\cdot\;$ the compiled substrate disposes};

  \node[blk, fill=siSlate, text width=2.2cm] (in) at (1.1, 1.25) {Text $\cdot$ images\\$\cdot$ sensors};
  \node[blk, fill=siNavy, text width=2.6cm] (enc) at (4.25, 1.25) {\textbf{NEURAL}\\\textbf{ENCODERS}\\(perception)};
  \node[blk, fill=siGold, text width=2.5cm] (cod) at (7.55, 1.25) {Hypervector codec\\bind $\cdot$ bundle\\$\cdot$ permute};
  \node[blk, fill=siNavy, text width=2.7cm] (sub) at (10.95, 1.25) {\textbf{DETERMINISTIC}\\\textbf{SUBSTRATE}\\records $\cdot$ provenance};

  \node[blk, fill=siSlate, text width=3.4cm] (qry) at (10.95, -0.35) {\textbf{Query engine:}\\unbind $+$ nearest neighbor};

  \node[blk, fill=siGreen, text width=4.6cm] (ans) at (5.6, -2.05) {match $\ge$ threshold $\tau$:\\\textbf{GROUNDED ANSWER}\\($+$ provenance)};
  \node[blk, fill=siRed, text width=3.1cm] (abs) at (10.95, -2.05) {no match ($<\tau$):\\\textbf{ABSTAIN (fail closed)}};

  \node[text width=3.6cm, align=center, font=\scriptsize\itshape\color{siSlate}] (note) at (1.85, -1.25)
    {Same inputs, same codebooks\\$\rightarrow$ bit-identical outputs.\\
     Add $=$ superpose.\; Delete $=$ subtract.\\
     No retraining pass~\cite{hersche2023}.};

  \draw[arr, color=siNavy] (in) -- (enc);
  \draw[arr, color=siNavy] (enc) -- (cod);
  \draw[arr, color=siNavy] (cod) -- (sub);
  \draw[arr, color=siNavy] (sub) -- (qry);
  \draw[arr, color=siGreen] (qry.south west) to[bend right=15] (ans.north east);
  \draw[arr, color=siRed] (qry.south) -- (abs.north);
\end{tikzpicture}
\caption{The division of labor in a synthesized system: neural encoders handle transduction; the deterministic substrate handles memory, reasoning, and the fail-closed answer/abstain decision, with provenance carried end to end.}
\label{fig:division-of-labor}
\end{figure}

Nor is the proposal a rejection of neural methods. The synthesis position---argued from cognitive science as ``neurocompositional computing''~\cite{smolensky2022} and demonstrated empirically by the NVSA results---is that neural networks are the right technology for transduction: turning pixels, audio, and raw text into structured representations. The synthesized substrate is the right technology for what happens next: storing, composing, editing, and querying those structures with guarantees. Perception proposes; the compiled substrate disposes (Fig.~\ref{fig:division-of-labor}).

\section{Core Tenets: Artificial versus Synthesized}
\label{sec:tenets}

\subsection{The Artificial Paradigm}

Intelligence realized primarily through statistical prediction. Knowledge is implicit in opaque parameters; when it is incomplete, the system invents, because plausible continuation is the objective function. Behavior is emergent, stochastic, and version-dependent; consistency across queries and over time is not guaranteed. Updating knowledge means retraining or brittle editing with side effects. Trust is bounded by the theoretical results of Section~\ref{sec:why-artificial}: a calibrated statistical generator cannot, even in principle, be made incapable of confident falsehood, and the evaluation ecosystem currently rewards the falsehood.

\subsection{The Synthesized Paradigm}

Intelligence assembled from representations and operations that are compiled, auditable, and reversible. Facts and structures are encoded, not approximated; updates are additive or subtractive without wholesale retraining; reasoning steps are algebraic and inspectable. Three commitments define the paradigm, each with an operational test validated in Section~\ref{sec:empirical}:
\begin{itemize}[leftmargin=1.4em,itemsep=3pt]
  \item \textbf{Honest.} Every assertion is grounded in a retrievable structure or replaced by explicit abstention. \textit{Operational test:} when the substrate contains no support for a query, the system must return absence---fail closed---rather than a plausible construction. Retrieval-stage hallucination is not suppressed; it is structurally unexpressible.
  \item \textbf{Capable.} Compositional binding, structured query, sequence and graph representation, and analogy are primitive operations, not emergent behaviors. \textit{Operational test:} systematic generalization---applying a learned rule to novel fillers---succeeds by construction of the binding algebra, the regime where pure statistical models measurably fail~\cite{hersche2026}.
  \item \textbf{Deterministic.} Identical structured inputs and identical stored state yield identical outputs, across runs and across time. \textit{Operational test:} bit-for-bit reproducibility of retrieval and reasoning under fixed codebooks and seeds, making the system's behavior a testable engineering artifact rather than a sampled distribution.
\end{itemize}

\begin{grounding}{two systems meet a fictional country}
Ask both paradigms for the capital of a country that does not exist---phrased confidently, as users do. The statistical system faces a familiar-shaped prompt and a plausibility gradient pointing somewhere; whether it declines depends on sampling temperature, phrasing, and post-training luck. The synthesized system computes a similarity score against its item memory, finds nothing within threshold, and returns absence---the same absence, every run, with the score available for audit. The honest answer is not a behavior the second system was persuaded into. It is the only output the algebra can produce.
\end{grounding}

The progression from AI to SI is thus a reframing of the objective function of the field. Instead of asking how well a system continues patterns, the central question becomes whether its knowledge can be compiled, audited, edited, and queried with predictable results---treating honesty, auditability, and determinism as first-class design constraints rather than post-hoc alignment targets. Notably, even within the statistical paradigm, the most credible current mitigation proposals point in the same direction: rewarding calibrated abstention over confident guessing~\cite{kalai2025} is a partial, behavioral approximation of what a synthesized substrate provides structurally.

\section{The Engineering Frontier: From Substrate to System}
\label{sec:frontier}

What separates the substrate from deployed systems is not open-ended research but bounded engineering---problems whose governing mathematics is known and whose remaining work is measurement, integration, and hardening. Five dominate:
\begin{itemize}[leftmargin=1.4em,itemsep=3pt]
  \item \textbf{Capacity and cleanup engineering at corpus scale.} The capacity theory exists~\cite{thomas2021,frady2018}, and Section~\ref{sec:exp-capability} verifies it up to $N = 1{,}000$; what remains is turning it into practiced engineering curves---how accuracy, latency, and memory trade against vocabulary size, superposition load, dimensionality, sparsity, and hierarchical or indexed cleanup for real knowledge corpora of billions of facts. This is characterization work, the analog of deriving a process design kit, not a search for missing science.
  \item \textbf{The language boundary.} Natural-language input and output must interface with the substrate without reintroducing generative fabrication at the seam: on output, any neural language component is constrained to verbalize only retrieved, grounded structures (its vocabulary of assertable content is the retrieval result, not the training distribution); on input, extraction candidates must enter memory tagged with source provenance so ingestion errors remain auditable and surgically correctable.
  \item \textbf{Hybrid arbitration.} ``Neural proposes, substrate disposes'' requires verification and cleanup gates that check not merely whether a neural candidate is well-formed but whether it is supported, with provenance carried end to end. As Section~\ref{sec:exp-capability} illustrates even inside pure VSA, omitting intermediate cleanup gates collapses multi-hop accuracy; the systems discipline is refusing to ship a proposer without its disposer.
  \item \textbf{Evaluation reform.} Benchmarks must score abstention, calibration, editability, and reproducibility as first-class outcomes---the change the hallucination theory itself prescribes~\cite{kalai2025}---so that honest systems stop losing to confident guessers on the scoreboard. This is a measurement-standards problem, and measurement standards are engineering artifacts.
  \item \textbf{Hardware co-design.} The substrate's affinity for sparse, in-memory, and low-precision computation is already demonstrated in silicon~\cite{langenegger2023,karunaratne2020}; the remaining work is productization---delivering the energy and cost profile that dense attention over long contexts cannot.
\end{itemize}

\section{Conclusion: Trustworthy Intelligence}
\label{sec:conclusion}

The Dartmouth aspiration---to describe intelligence so precisely that a machine can simulate it---has been fulfilled beyond its authors' imagination, and the fulfillment has exposed the limit of the aspiration itself. Simulation was achieved; trust was not. The theoretical results of the past two years establish that within the statistical-continuation paradigm, trust cannot be fully achieved: hallucination is a load-bearing feature of the architecture, entrenched further by the incentives of the evaluation ecosystem.

Synthesized Intelligence reframes the objective. The practical test is straightforward and threefold: Can systems be built whose answers are trustworthy because ungrounded retrieval-stage assertion is structurally unexpressible? Whose knowledge can be edited---added, revised, deleted---without unpredictable side effects? And whose behavior remains bit-for-bit consistent under repeated identical conditions? Vector Symbolic Architectures and their neuro-symbolic hybrids, as advanced in the NVSA line of work, grounded in three decades of representational theory, and verified empirically in Section~\ref{sec:empirical}, provide concrete technical foundations for answering yes: high-dimensional distributed representations that support exact symbolic operations while retaining the robustness and perceptual reach of neural methods.

The technical pieces exist. What remains to be fully embraced is the commitment: honesty, auditability, and determinism as non-negotiable design constraints, taken up front, rather than alignment problems deferred to the end. Only under that commitment does the resulting intelligence cease to be merely artificial and become something that can be responsibly synthesized, deployed, and relied upon.

\end{document}